\documentclass[reqno]{amsart}

\usepackage[utf8]{inputenc}

\usepackage[T1]{fontenc}
\usepackage{listings}
\usepackage{titlesec}
\usepackage{pict2e}
\usepackage{comment}
\usepackage{textcase}
\usepackage{tikz}
\usepackage{yfonts}
\usetikzlibrary{arrows.meta}
\usepackage[hidelinks]{hyperref}
\usepackage{url}

\usepackage{algpseudocode}
\algrenewcommand\textproc[1]{\textnormal{#1}}
\usepackage{microtype}
\usepackage{caption}
\usepackage[T1]{fontenc}
\usepackage{lmodern}

\usepackage{epsf,amsfonts,amsmath,amsthm}
\usepackage{booktabs,subcaption,amsfonts,dcolumn}
\newcolumntype{d}[1]{D..{#1}}

\usepackage{color}

\definecolor{codegreen}{rgb}{0,0.6,0}
\definecolor{codegray}{rgb}{0.5,0.5,0.5}
\definecolor{codepurple}{rgb}{0.58,0,0.82}
\definecolor{backcolour}{rgb}{0.95,0.95,0.92}

\usepackage{amsthm}

\newtheorem{theorem}{Theorem}[section]
\newtheorem{lemma}[theorem]{Lemma}

\newtheorem{remark}[theorem]{Remark}

\usepackage{graphicx}
\usepackage{amsmath,amsfonts,amsthm}
\usepackage{amsmath,stackengine}
\usepackage{algorithm}
\usepackage{amssymb}

\titleformat{\subsection}[runin]
  {\normalfont\large\bfseries}{\thesubsection}{1em}{}

\makeatletter
\renewcommand{\@seccntformat}[1]{\csname the#1\endcsname. }
\makeatother

\usepackage{calrsfs}
\DeclareMathAlphabet{\pazocal}{OMS}{zplm}{m}{n}
\newcommand{\A}{\pazocal{A}}

\newcommand{\Ca}{\pazocal{C}}
\newcommand{\Da}{\pazocal{D}}

\newcommand{\Pa}{\pazocal{P}}

\newcommand{\Ra}{\pazocal{R}}
\newcommand{\Sa}{\pazocal{S}}

\usepackage{esint}

\renewcommand{\vec}[1]{\mathbf{#1}}
\renewcommand{\d}{\,\mathrm{d}}

\newcommand{\init}{\mathrm{init}}
\newcommand{\term}{\mathrm{term}}
\newcommand{\target}{\mathrm{target}}
\newcommand{\Dom}{\mathrm{Dom}}
\newcommand{\MCTS}{\mathrm{MCTS}}

\numberwithin{equation}{section}

\newcommand{\mycomment}[1]{}

\usepackage{amsthm}
\usepackage{bbm}

\numberwithin{equation}{section}

\title[Ad hoc proof automation via MCTS]{Ad hoc proof automation via Monte Carlo tree search}

\author[M. Feischl]{Michael Feischl}
\address{Institute of Analysis and Scientific Computing, Vienna University of Technology,
Wiedner Hauptstra{\upshape{\ss}}e 8-10, A-1040 Vienna, Austria.}
\email{michael.feischl@asc.tuwien.ac.at}

\author[P. Grohs]{Philipp Grohs}
\address{Faculty of Mathematics, University of Vienna, Oskar-Morgenstern-Platz 1, A-1090
Vienna, Austria and Johann Radon Institute for Computational and Applied Mathematics, Austrian Academy of Sciences, Altenberger Stra{\upshape{\ss}}e 69 A-4040 Linz, Austria.}
\email{philipp.grohs@univie.ac.at}

\author[P. Paraschis]{Panagiotis Paraschis}
\address{Institute of Analysis and Scientific Computing, Vienna University of Technology,
Wiedner Hauptstra{\upshape{\ss}}e 8-10, A-1040 Vienna, Austria and Faculty of Mathematics, University of Vienna, Oskar-Morgenstern-Platz 1, A-1090
Vienna, Austria.}
\email{panagiotis.paraschis@asc.tuwien.ac.at}
\date{}

\begin{document}

\begin{abstract}
We introduce a framework for the automated construction of proofs of mathematical estimates using Monte Carlo tree search. Proof problems are represented by a preordered state space together with admissible actions corresponding to valid applications of known mathematical lemmata. The method is developed in detail for multiplication estimates in Sobolev spaces and tested on both a basic product estimate and a trilinear form arising in stationary magnetohydrodynamics. As a second illustration, we apply the same framework to Gowers norm estimates obtained through iterated Cauchy--Schwarz inequalities.
\end{abstract}

\maketitle

\section{Introduction}\label{sec:intro}

\subsection{Scope and main contribution.}\label{subsec:scope}
Automated theorem proving is a subject that has recently drawn a lot of attention in the wider mathematical community, especially after the groundbreaking progress in AI-generated proofs. A concrete example of the latter is the proof of blow-up for solutions of the Navier--Stokes equations with artificial smooth data, which was a longstanding problem in the analysis of PDEs. The search for this proof used an internal OpenAI model~\cite{openai2026navierstokes} at an estimated computational cost of roughly ten million US dollars~\cite{altman2026navierstokes}. Alongside such large-scale efforts, an important goal is to develop methods of proof assistance that individual mathematicians can use on an ordinary laptop.

The purpose of this work is to automate a class of mathematical proofs for which the individual arguments are standard, but the number of possible ways of combining them makes the construction of a complete proof laborious, rather than generating new ideas for tackling open problems. We have in mind, in particular, estimates that are obtained by consecutive applications of a relatively small collection of well-established lemmata. In such problems, the difficulty is typically not to verify any single step once it has been proposed, but rather to decide which estimate should be applied, to which part of the current expression, and in which order. Examples of this situation arise routinely in the analysis of partial differential equations, where in many cases, one typically combines standard lemmata, such as H\"older inequalities and Sobolev embeddings, as well as in additive combinatorics, where a suitable sequence of Cauchy--Schwarz inequalities may be required in order to obtain a prescribed Gowers norm estimate; see, e.g., \cite{BehHol,Gowers2001,Tao2010,Manners1,Manners2}.

To that end, we formulate the proof automation problem in a problem-independent framework. The basic object is a preordered state space $(\Sa,\preceq)$, whose elements represent mathematical quantities or upper bounds. A proof step is represented by an action $f:\operatorname{Dom}(f)\subset\Sa\to\Sa$ satisfying
\[
        s\preceq f(s) \qquad\text{for all }s\in\operatorname{Dom}(f),
\]
and the available actions at a given state are exactly those whose assumptions are satisfied there. In addition, a problem-dependent simplification map may be employed in order to replace a state by a simpler upper bound before the search is continued. Once the state space, the actions and their domains, the terminal states and the reward function have been specified, the remaining task is combinatorial: one has to select a sequence of admissible actions which connects the initial state to a terminal state yielding the desired estimate. We employ Monte Carlo tree search (MCTS) for this purpose; the corresponding abstract framework is presented in Section \ref{sec:alg}.

An important feature of this point of view is the separation between the mathematical validity of the proof steps and the mechanism used to search for them. The action space is constructed from valid mathematical estimates, and the simplification routine is required to preserve the preorder in the same direction. Consequently, MCTS is used only to decide which admissible step should be explored or selected; it does not determine whether that step is mathematically valid. In particular, the stochastic nature of the algorithm affects the discovery of a proof, but not the validity of a proof once a successful sequence of actions has been produced. The method considered here does not require a training set of existing proofs or a learned policy or value function. Instead, the problem-dependent information is supplied explicitly through the mathematical state and action spaces and through the reward assigned to terminal states.

The scope of the work at hand is therefore different from that of a general-purpose automated theorem prover. We do not attempt to provide a universal logical language, nor to discover new lemmata from first principles. Rather, the input of the method contains a collection of mathematical tools that one would naturally use in a hand-written proof, together with the precise conditions under which each of them may be applied. The aim of the algorithm is to automate the selection and composition of these tools. Accordingly, the output is a sequence of ordinary mathematical estimates, rather than a proof term in a foundational proof assistant. This is also the reason for the term \emph{ad hoc} in the title: the mathematical description of the states and actions is adapted to the class of estimates under consideration, whereas the MCTS component of the algorithm is independent of the particular application.

We test this framework on two different model problems. The first one, which constitutes the main application of the paper, concerns multiplication estimates in Sobolev spaces. In Section \ref{sec:sobolev}, we give a complete realization of the abstract framework in this setting: the states are sums of Sobolev and Lebesgue norms, while the actions are based on the definition of the Sobolev norm, the Leibniz rule, H\"older's inequality and Sobolev embeddings. A problem-dependent simplification routine is used to absorb weaker terms and to replace seminorms by suitable Sobolev norms. Section \ref{sec:benchmark} contains two computational experiments. The first is a direct Sobolev multiplication estimate, whereas the second is motivated by the boundedness of a trilinear form arising in the weak formulation of stationary incompressible magnetohydrodynamics; see, e.g., \cite{Gunz1991}. In both cases, the algorithm produces a complete chain of estimates from the initial quantity to the prescribed upper bound.

As a second, shorter illustration, we apply the same problem-independent algorithm to Gowers norm estimates for multilinear averages over systems of linear forms. In this setting, the admissible actions are based on repeated applications of the Cauchy--Schwarz inequality; see, \cite{Manners1,Manners2}. The corresponding model problem and two automated examples are summarized in Section \ref{subsec:description}; the implementation and the complete proof outputs are provided together with the computational material accompanying the paper. This second example is included to demonstrate how the same search mechanism can be used with a substantially different mathematical state and action space, rather than providing an exhaustive exposition of the automation of the proof machinery in \cite{Manners1,Manners2}. In particular, it is worth noting that after \texttt{codex} was supplied with the abstract framework in Section \ref{sec:alg}, the description of the Sobolev norm model problem in Section \ref{sec:sobolev} and the corresponding codes, it was able to generate the codes and documentation for the automated proof of the Gowers norm model problem fairly easily; the latter showcases the transferability of the framework from one model problem to another and, possibly, the applicability to several mathematical problems from different areas.

\subsection{Related results.}\label{subsec:rel}
The MCTS algorithm has been employed for automated theorem proving in several works; see [5] for a survey of MCTS. Färber, Kaliszyk and Urban [7], e.g., employ MCTS in the context of tableau calculi. The states considered therein are partially constructed tableaux (i.e., trees of logical statements), while the available actions correspond to applicable inference rules of the respective calculus. A proof is found once all the branches of the tableau have been closed by deriving contradictions. Since a simulation need not yield a complete proof, the authors consider several reward functions for the resulting tableaux, based, e.g., on the proportion of closed branching subgoals or on information extracted from previously found proofs. The implementation is based on the prover leanCoP. Similarly to the algorithm presented in Section 2, the admissible proof steps are prescribed a priori, while the selection of these steps is carried out with the aid of MCTS. In the present work, however, the states and actions are defined in terms of the mathematical estimates under consideration, rather than in terms of a logical calculus.

The MCTS algorithm is also employed in \emph{TacticToe}, developed by Gauthier et al. \cite{Gauthier2021} within the framework of the interactive theorem prover HOL4. The proof steps therein are based on so-called tactics, i.e., commands which reduce the problem of proving a given formal statement to that of proving a collection of auxiliary statements (subgoals). With the aid of previously established proofs, the authors train predictors for both the choice of a tactic (including its arguments) and the evaluation of the resulting goals, and employ these predictors in the MCTS algorithm. The fact that a tactic may yield several subgoals motivates the use of hypergraphs in the MCTS-inspired algorithm of Lample et al. \cite{Lample2022}, referred to as \emph{HyperTree Proof Search}: a single hyperedge connects a goal to all the subgoals resulting from a given tactic, since all the latter have to be proved. The authors employ learned models for the selection of tactics and the evaluation of goals, which are further trained on the basis of the results of the search. More recently, Xin et al. \cite{Xin2025} employ a language model to generate proofs within the proof assistant Lean 4. In their variant of MCTS, referred to as \emph{RMaxTS}, one retains the part of an unsuccessful proof attempt that has been verified by the proof assistant and searches for a suitable continuation thereof; in particular, the discovery of previously unvisited tactic states is rewarded. In contrast to these approaches, the implementation of the algorithm presented below does not require training: the actions and the reward function are prescribed for the particular class of estimates.

Ganesalingam and Gowers \cite{GanGow2017} develop an automated prover for elementary mathematical statements, primarily in the context of metric space theory, with the aim of generating proofs similar to handwritten ones. The prover keeps track of the available assumptions and the statements that remain to be proved. Using a supplied library of definitions and results, its tactics perform operations such as expanding a definition, deriving a consequence of known assumptions, or reducing a goal to other statements sufficient to establish it. The different types of tactics have a prescribed order of priority; at each step, the first effective tactic in this ordering is applied to the current proof state. The resulting reasoning steps are then converted into mathematical prose to produce the written proof. While we employ a different mechanism for the selection of proof steps, the present work likewise aims at generating proofs whose individual steps correspond to ordinary mathematical arguments.

Of particular relevance to the automated proof of estimates is the work of Fawzi et al. \cite{Fawzi2019}. The authors seek upper bounds $f(x)\leq C$ under polynomial equality and inequality constraints. Such a bound is proved by expressing $C-f$, using the equality constraints, as a linear combination with nonnegative coefficients of polynomials already known to be nonnegative under the assumptions. This representation establishes $C-f\geq0$, and hence the desired estimate. Rather than generating a large collection of these auxiliary inequalities in advance, the authors construct them progressively by elementary algebraic rules, using deep reinforcement learning to select which inequalities to derive. At each step, a linear programming problem determines the smallest $C$ that can be certified using the current collection; improvements in this bound are used to assign rewards. Both approaches therefore seek suitable compositions of valid mathematical steps. In the present paper, this search is formulated in a preordered state space, where actions successively estimate one state by another, and the choice of actions is made by MCTS without training.

The present work thus combines the use of MCTS for automated proof search with the construction of proofs from prescribed mathematical arguments, the latter aspect being closer in spirit to \cite{GanGow2017} and \cite{Fawzi2019}. In contrast to the aforementioned MCTS-based theorem provers, no formalization within a particular logical calculus or proof assistant is required. The validity of each action follows from a mathematical lemma, while the selection and composition of the available actions are carried out with the aid of MCTS, without relying on a learned policy or a prescribed ranking of the actions. The resulting proof is a chain of ordinary mathematical estimates, whereas the problem-independent search algorithm remains the same for different choices of the state and action spaces, the simplification procedure and the reward function. This framework is presented in Section \ref{sec:alg}, while in Section \ref{subsec:description} we briefly describe the two model problems considered in this work.

\subsection{A brief description of the model problems.}\label{subsec:description}
The proposed algorithm is tested on two different model problems. However, for simplicity of the presentation, we shall only present the details for the first --- and simpler --- model problem in Section \ref{sec:sobolev}, while a brief description of the second model problem will be given in the current subsection.

\subsubsection{Sobolev norm estimates.}\label{subsubsec:sobolev}
With the standard notation $W^{k,p}(\Omega)$ for Sobolev spaces (see, e.g., \cite{Adams}), the first model problem is to prove an estimate
\begin{equation*}
    \|uvw\|_{W^{k,p}(\Omega)} \lesssim \|u\|_{W^{k_1,p_1}(\Omega)}\|v\|_{W^{k_2,p_2}(\Omega)}\|w\|_{W^{k_3,p_3}(\Omega)} \quad \forall u,v,w\in C^\infty_0(\Omega),
\end{equation*}
with given $k,k_1,k_2,k_3\in\mathbb{N}_0$ and $p,p_1,p_2,p_3\in[1,\infty]$. The main idea is to prove estimates of the above form, by consecutive applications of well-established lemmata, such as H\"{o}lder's inequalities or Sobolev embeddings; an extensive exposition is given in Section \ref{sec:sobolev}.

\subsubsection{Gowers norm estimates.}\label{subsubsec:gowers}
Let $p>5$ be a prime number and denote by $\mathbb{Z}_p = \mathbb{Z}/p\mathbb{Z}$ the cyclic group of integers modulo $p$. For $n\in\mathbb{N}$, $q\geq 2$ and a function $f:\mathbb{Z}_p^n\to\mathbb{C}$ with $|f|\leq 1$, its Gowers norm of order $q$ is defined via 
\begin{equation}\label{gnorm}
    \|f\|_{U^q(\mathbb{Z}_p^n)} := \left( \mathbb{E}_{x,h_1,\dotso,h_q\in\mathbb{Z}_p^n}\left[ \prod_{\omega\in\{0,1\}^q}\Ca^{|\omega|}f\left( x + \sum_{i=1}^q\omega_i h_i \right) \right] \right)^{2^{-q}};
\end{equation}
here, $\mathbb{E}$ denotes the normalized average over independently and uniformly chosen variables in $\mathbb{Z}_p^n$, $|\omega|=\omega_1 + \dotso + \omega_q$ and $\Ca^k$ denotes the complex conjugation for $k$ odd and the identity operator for $k$ even; see, \cite{Gowers2001, Tao2010} for extensive presentations.

The model problem then reads: given $q\geq 2$, $p>5$ prime, $m,d\in\mathbb{N}$, linear maps $\ell_1,\dotso\ell_m:\mathbb{Z}_p^{n\times d}\to \mathbb{Z}_p^n$, $\omega_1,\dotso,\omega_m\in\{0,1\}$ and $k\in\mathbb{N}$, find the proof (if such exists) of
\begin{equation}\label{gowers}
    \left| \mathbb{E}_{x_1,\dotso,x_d\in\mathbb{Z}_p^n}\left[ \prod_{i=1}^m \Ca^{\omega_i}f_i(\ell_i(x_1,\dotso,x_d)) \right] \right| \leq \|f_1\|_{U^q(\mathbb{Z}_p^n)}^{1/k},
\end{equation}
for all $f_1,\dotso,f_m:\mathbb{Z}_p^n\to\mathbb{C}$ with $|f_i|\leq 1$, $n\in\mathbb{N}$. The idea behind proving \eqref{gowers} is to consecutively separate apply Cauchy--Schwarz inequalities.  In particular, at each step, one holds suitable linear forms fixed, applies Cauchy–Schwarz to the resulting conditional average, and bounds the factors depending only on the fixed forms by 1; for details, see \cite{Manners1, Manners2}. This machinery for proving \eqref{gowers} can be automated with the algorithm presented below. 

\subsection{Outline.}\label{subsec:outline}
The remainder of this work is structured as follows. In Section \ref{sec:alg}, we present the algorithm in a problem-independent framework. In Section \ref{sec:sobolev}, we present in detail the implementation of the algorithm in the context of multiplication estimates in Sobolev spaces. Section \ref{sec:benchmark} is devoted to the benchmarks considered for the implementation of the automated proof algorithm. Finally, a conclusion is included in Section \ref{sec:concl}.

\section{The problem-independent algorithm}\label{sec:alg}
First of all, we shall set up the framework for the implementation of the proof automation algorithm, based on the so-called Monte Carlo tree search (MCTS); see below, for details. We consider a preordered space $(\Sa, \preceq)$, which will be referred to as the \emph{state space} throughout the paper. We also consider the subsets $\Sa_\init$ and $\Sa_\term$ of \emph{initial} and \emph{terminal} states, respectively; the problem that will concern us in the remainder of the paper at hand, reads:

\begin{equation}\label{abstP}
    \text{Given } s_\init\in\Sa_\init \text{ and } s_\target\in\Sa_\term, \text{ find a proof of } s_\init \preceq s_\target.
\end{equation}

As we will see below, if the desired ``inequality'' in \eqref{abstP} is true, then the automated proof algorithm will most likely find the proof of some auxiliary estimate $s_\init \preceq s_\term$, for a suitable $s_\term \preceq s_\target$, rather than the proof of \eqref{abstP} directly. Motivated by the latter, for a fixed $s_\target$, we define the set $\Sa(s_\target)\subset\Sa_\term$ of \emph{target states} via
\begin{equation}\label{targetspace}
    \Sa(s_\target) := \{s\in\Sa_\term: \text{ } s \preceq s_\target\}.
\end{equation}
With the aid of the latter set, when the algorithm finds the proof of $s_\init \preceq s_\term$, then the fact that $s_\term\in\Sa(s_\target)$ directly yields the desired estimate.

For the derivation of the proof, we will also make use of the so-called \emph{action space} $\A$, consisting of functions $f:\Dom(f)\subset\Sa\to\Sa$, which will play the role of the lemmata, leading to a step $s\preceq f(s)$ in the proof (or in a simulation from the MCTS algorithm), provided that $s\in\Dom(f)$. To that end, for each $s\in\Sa$, we consider the set $\A_s\subset\A$ of \emph{available actions} from $s$, defined via
\begin{equation}\label{feasActs}
    \A_s := \{f\in\A: \text{ } s\in\Dom(f)\}.
\end{equation}
This set essentially consists of the lemmata, whose assumptions the state $s$ satisfies. For the implementation of the MCTS algorithm, we will also employ a (problem-dependent) reward function $\Ra : \Sa_\term \to [0,1]$. The choice of the latter function is critical, since it determines how close a terminal state is to the desired upper bound. In particular, $\Ra(s)=1$ if $s\in\Sa(s_\target)$ and $\Ra(s)\in[0,1)$, otherwise; we postpone the details to the next section, whereby a specific model problem will be considered, thus providing a more intuitive understanding of the setting. 

For the moment, we consider a tree $\mathbb{T}$, with a root $v_0$, representing the initial state $s_\init$; in order to avoid overhead, hereafter, we do not distinguish between a node of the tree and its representative in $\Sa$, i.e., in this case, $s_\init\in\Sa$ also denotes the root of $\mathbb{T}$. The children $s'$ of a node $s\in\Sa$ are all the states, satisfying $s \preceq s'$ and $s'=f(s)$ for some $f\in\A_s$, while the terminal nodes are not expanded further, i.e., they are leaf nodes. Now, if we expand any given node $s$ through all the available actions in $\A_s$, then, one could theoretically find at least one path of $\mathbb{T}$, starting with the root $s_\init$ and leading to a target node $s_\term\in\Sa(s_\target)$, thus proving the estimate in problem \eqref{abstP}. However, in practice, the expansion of the whole tree has exponential complexity --- possibly, with a large base --- and hence, it is not feasible.

This observation motivates the implementation of the MCTS algorithm (see, e.g., \cite{Browne2012, CoMu2014, KoSzWil2006, SchWin2008, SwGo2023} and the references therein), in which, instead of expanding the whole tree, we simulate random paths for a large enough number of iterations $n_\MCTS\in\mathbb{N}$ and then we select the action, leading to the maximum average reward. In particular, at each iteration of the MCTS algorithm, the so-called \emph{upper confidence bound} (UCB) is assigned at the end of the respective simulation, based on a problem-dependent reward function; then, states with larger UCB-values are preferred in the next simulations, if all their ``siblings'' have been selected at least once. The UCB has two competing components: the exploitation, which favors the states leading to high average rewards, and the exploration, which adds a large contribution to the UCB-value, if the respective state has been selected just a few times; this gives the algorithm the flexibility of retrying actions that may have led to low rewards, due to unfavourable random selections in the simulations, but could potentially lead to higher rewards. For finite-depth, finitely branching trees with bounded rewards, \cite{KoSzWil2006} proves consistency of the UCB-based MCTS algorithm (UCT): under its exploration assumptions, the probability of selecting a suboptimal root action tends to zero as the number of simulations increases.

Note that, as we will see below, an implementation of the MCTS algorithm is carried out at each step of the proof, thus the output of each MCTS implementation is not the whole proof, but only the next step, which is potentially the most promising to eventually lead to the desired target state; in particular, several MCTS implementations are carried out until the proof is found. 

Before we present the full algorithm for the solution of problem \eqref{abstP}, we also introduce an abstract function $\texttt{Simplify}():\Da_\texttt{S}\subset\Sa\to\Sa$, with the following property:
\begin{equation}
    \text{for } s\in\Da_\texttt{S}, \text{ there holds } s \preceq \texttt{Simplify}(s).
\end{equation}
The purpose of this function is to estimate a state $s$ by a simpler state before entering it to the MCTS algorithm; the notion of ``simplicity'' --- if such exists --- depends on the problem, and an example of such a function will be given in the next section, in the context of multiplication in Sobolev spaces. Obviously, one could skip this step, by simply setting $\Da_\texttt{S}=\varnothing$. Even though the MCTS algorithm has been extensively studied in the literature, we present it in Algorithm \ref{alg:mcts} for completeness.

\begin{algorithm}[ht]
\caption{Monte Carlo Tree Search}
\label{alg:mcts}
\footnotesize

\noindent
\begin{minipage}[t]{0.475\linewidth}
\vspace{0pt}
\begin{algorithmic}
\Function{\texttt{MCTS}}{$s_0,n_{\MCTS},\sigma$}
    \State Create root node $s_0$
    \State Initialize $N(s_0) \gets 0$, $\overline{\Ra}(s_0) \gets 0$
    \For{$j=1,\ldots,n_{\MCTS}$}
        \State $s_{\mathrm{new}} \gets \Call{\texttt{Select}}{s_0,\sigma}$
        \State $\Delta \gets \Call{\texttt{Simulate}}{s_{\mathrm{new}}}$
        \State \Call{\texttt{Backup}}{$s_{\mathrm{new}},\Delta$}
    \EndFor
    \State \Return \Call{\texttt{BestChild}}{$s_0,0$}
\EndFunction

\Statex
\Function{\texttt{Select}}{$s,\sigma$}
    \While{$s \notin \Sa_\term$}
        \If{$s$ is not fully expanded}
            \State \Return \Call{\texttt{Expand}}{$s$}
        \Else
            \State $s \gets \Call{\texttt{BestChild}}{s,\sigma}$
        \EndIf
    \EndWhile
    \State \Return $s$
\EndFunction

\Statex
\Function{\texttt{Expand}}{$s$}
    \State Choose an untried $f\in \A_s$ uniformly at random
    \State Add child $s'=f(s)$ to $s$
    \State Initialize $N(s') \gets 0$, $\overline{\Ra}(s') \gets 0$
    \State \Return $s'$
\EndFunction
\end{algorithmic}
\end{minipage}
\hfill
\begin{minipage}[t]{0.012\linewidth}
\vspace{0pt}
\centering
\rule[-0.6em]{0.4pt}{0.42\textheight}
\end{minipage}
\hfill
\begin{minipage}[t]{0.475\linewidth}
\vspace{0pt}
\begin{algorithmic}
\Function{\texttt{BestChild}}{$s,\sigma$}
    \State \Return $\displaystyle                                               
        \arg\max_{s'\in \operatorname{children}(s)}                             
        \left( \frac{\overline{\Ra}(s')}{N(s')} + \sigma\sqrt{\frac{\log N(s)}{N(s')}} \right)$
\EndFunction

\Statex
\Function{\texttt{Simulate}}{$s$}
    \While{$s \notin \Sa_\term$}
        \State Choose $f\in \A_s$ uniformly at random
        \State $s \gets f(s)$
        \If{$s\in\Da_{\mathrm{S}}$}
            \State $s \gets \Call{\texttt{Simplify}}{s}$
        \EndIf
    \EndWhile
    \State \Return $\Ra(s)$
\EndFunction

\Statex
\Function{\texttt{Backup}}{$s,\Delta$}
    \While{$s\in\Sa$}
	\State $N(s) \gets N(s)+1$
        \State $\overline{\Ra}(s) \gets \overline{\Ra}(s)+\Delta$
        \State $s \gets \operatorname{parent}(s)$
    \EndWhile
\EndFunction
\end{algorithmic}
\end{minipage}

\end{algorithm}

Here, $\mathrm{parent}(s)$ denotes the parent of a non-root node representing a $s$, while $\mathrm{parent}(s_0):=\varnothing\notin\Sa$. We observe that the critical component for the choice of the output child in the MCTS algorithm is the so-called \emph{upper confidence bound} (UCB) in \texttt{BestChild}(), defined by the function $\mathrm{UCB}_\sigma:\Sa\to\mathbb{R}$ (where $\sigma$ is a fixed nonnegative penalty parameter), with
\begin{equation}\label{ucb}
    \mathrm{UCB}_\sigma(s) := \left( \frac{\overline{\Ra}(s)}{N(s)} + \sigma\sqrt{\frac{\log N(\operatorname{parent}(s))}{N(s)}} \right), \text{ } s\in\Sa,
\end{equation}
since it determines which child looks the most promising. This function is split in two terms; the first one is the \emph{exploitation} $\overline{\Ra}(s)/N(s)$, which gives large UCB-values to nodes with high average reward. In contrast, the \emph{exploration} term $\sqrt{\log N(\operatorname{parent}(s))/N(s)}$ assigns large UCB-values to nodes that may have a low average reward, but they have not been selected too many times and thus have not shown their full potential.

Now, we are in a position to present the proof automation Algorithm \ref{alg:proof}, whose output is a queue $[s_1,\dotso,s_N]$, such that 
\begin{equation*}
    s_\init = s_1 \preceq \dotsb \preceq s_N = s_\target,
\end{equation*}
if a proof is indeed found, otherwise it is the statement that it did not find any proof; this could be the case, e.g., if the desired estimate is false, or if the number $n_\MCTS$ of MCTS iterations is not sufficiently large.

\begin{algorithm}[ht]
\caption{Automated proof of $s_\init \preceq s_\target$}
\label{alg:proof}
\footnotesize

\noindent
\vspace{0pt}
\begin{algorithmic}
\Function{\texttt{Proof}}{$s_\init,s_\target,n_\MCTS,\sigma$}
    \State Initialize $s \gets s_\init$; $\texttt{queue} \gets [s]$
    \While{$s \notin \Sa_\term$}
        \If{$s\in\Da_\texttt{S}$}
            \State $s \gets \texttt{Simplify}(s)$
            \State Add $s$ to \texttt{queue}
        \EndIf
        \State $s \gets \texttt{MCTS}(s, n_\MCTS,\sigma)$
        \State Add $s$ to \texttt{queue}
    \EndWhile
    \If{$s\in\Sa(s_\target)$}
        \State Add $s_\target$ to \texttt{queue}
    \Else
        \State \Return ``Proof not found''
    \EndIf
    \State \Return \texttt{queue}
\EndFunction
\end{algorithmic}

\end{algorithm}

\section{Application in multiplication in Sobolev spaces}\label{sec:sobolev}
\subsection{Notation.}\label{subsec:notation}
Before we move on to an application of Algorithm \ref{alg:proof} to a fixed model problem, we will set up some standard notation from functional analysis and the theory of partial differential equations; see, e.g., \cite{Adams, Brezis}. First of all, we consider a generic bounded Lipschitz domain $\Omega\subset\mathbb{R}^d$ ($d\in\mathbb{N}$). For a sufficiently smooth function $u:\Omega\to\mathbb{R}$ and a multi-index $\alpha=(\alpha_1, \dotso, \alpha_d)\in\mathbb{N}_0^d$, with $|\alpha| = \alpha_1 + \dotso + \alpha_d$, we denote by $\partial^\alpha u$ the $\alpha$-th partial derivative of $u$ (in the distributional sense), i.e.,
\begin{equation*}
    \partial^\alpha u(x_1,\dotso,x_d) := \frac{\partial^{|\alpha|}u}{\partial x_1^{\alpha_1}\dotsb\partial x_d^{\alpha_d}}(x_1,\dotso,x_d), \text{ } (x_1,\dotso,x_d)\in\Omega.
\end{equation*}
Moreover, if $C(\Omega)$ is the space of continuous functions $u:\Omega\to\mathbb{R}$, then we denote by
\begin{equation*}
    C_0^\infty(\Omega) := \left\{ u\in C(\Omega): \text{ } \partial^\alpha u\in C(\Omega) \text{ for all } \alpha\in\mathbb{N}_0^d, \text{ and } u \text{ has a compact support} \right\},
\end{equation*}
the space of compactly supported smooth functions. For $p\in[1,\infty)$, we define the Lebesgue spaces
\begin{equation*}
    L^p(\Omega) := \left\{ u:\Omega\to\mathbb{R} \text{ measurable } \Big| \text{ } \int_\Omega|u|^p\d \vec{x} < \infty \right\},
\end{equation*}
endowed with the norms
\begin{equation}\label{Lp}
    \|u\|_{L^p(\Omega)} := \left( \int_\Omega|u|^p\d \vec{x} \right)^{1/p},
\end{equation}
as well as the space
\begin{equation*}
    L^\infty(\Omega) := \left\{ u:\Omega\to\mathbb{R} \text{ measurable } \big| \text{ } u \text{ is essentially bounded} \right\},
\end{equation*}
equipped with the norm
\begin{equation}\label{Linf}
    \|u\|_{L^\infty(\Omega)} := \operatorname*{ess\text{ }sup}_{\vec{x}\in\Omega}|u(\vec{x})|.
\end{equation}
For $k\in\mathbb{N}_0$, $p\in[1,\infty]$, we also consider the Sobolev spaces 
\begin{equation*}
    W^{k,p}(\Omega) := \left\{ u\in L^p(\Omega): \text{ } \partial^\alpha u\in L^p(\Omega) \text{ for all } \alpha\in\mathbb{N}_0^d \text{ with } |\alpha| \leq k \right\},
\end{equation*}
equipped with the norms
\begin{equation}\label{W1p}
    \|u\|_{W^{k,p}(\Omega)} := \sum_{|\alpha|\leq k} \|\partial^\alpha u\|_{L^p(\Omega)}.
\end{equation}
We observe that $W^{0,p}(\Omega) = L^p(\Omega)$, while for $p=2$, we simplify the notation to $H^k(\Omega):=W^{k,2}(\Omega)$.

Throughout the remainder of the paper, we will make use of the shorthand notation $f \lesssim g$, for the inequality $f \leq Cg$, for some generic positive constant $C$, whose dependencies we will be specifying. Moreover, we will also use the notation $f\sim g$, if $f\lesssim g \lesssim f$.

Last but not least, for two Banach spaces $(X,\|\cdot\|_X)$ and $(Y,\|\cdot\|_Y)$, we will say that $X$ is continuously embedded in $Y$, and denote by $X \hookrightarrow Y$, if $X\subset Y$, and for all $v\in X$, there holds $\|v\|_Y \lesssim \|v\|_X$, where the hidden constant is independent of $v$.

\subsection{The model problem.}\label{subsec:model}
To fix ideas, we consider the model problem of proving inequalities for multiplication in Sobolev spaces, see, e.g., \cite{BehHol}. The problem reads: given $k,\ell_1,\ell_2,\ell_3\in\mathbb{N}_0$ and $p,q_1,q_2,q_3\in[1,\infty]$, find the proof (if one exists) of the estimate
\begin{equation}\label{model}
    \|u_1 u_2 u_3\|_{W^{k,p}(\Omega)} \lesssim \|u_1\|_{W^{\ell_1,q_1}(\Omega)}\|u_2\|_{W^{\ell_2,q_2}(\Omega)}\|u_3\|_{W^{\ell_3,q_3}(\Omega)} \quad \forall u_1, u_2, u_3\in C_0^\infty(\Omega);
\end{equation}
here, the hidden constant is independent of $u_1$, $u_2$ and $u_3$, but it may depend on the rest of the parameters. The assumption $u_i\in C_0^\infty(\Omega)$, $i=1,2,3$, is enforced so that the norms in the above estimate are always well-defined for any choice of $k,\ell_1,\ell_2,\ell_3\in\mathbb{N}_0$ and $p,q_1,q_2,q_3\in[1,\infty]$. It may look too restrictive at first glance, but in fact, if \eqref{model} holds for such $u_i$'s, then a standard density argument yields \eqref{model} for the minimal regularity assumptions $u_i\in W^{\ell_i,q_i}(\Omega)$ as well. The state space for the automated proof of \eqref{model} will be built around the actions, which rely on three fundamental lemmata/theorems; see, e.g., \cite{Adams, Brezis} for the proofs. We start with the standard multivariate Leibniz rule.

\begingroup
\renewcommand{\thelemma}{A\arabic{lemma}}

\begin{lemma}\label{lem:leibniz}
    Let $u,v,w\in C_0^\infty(\Omega)$. Then, for all $\alpha\in\mathbb{N}_0^d$, there holds
    \begin{equation}\label{leibniz}
        \partial^\alpha (uvw) = \sum_{\beta\leq\alpha}\sum_{\gamma\leq\beta}\binom{\alpha}{\beta}\binom{\beta}{\gamma}\partial^\gamma u \partial^{\beta-\gamma} v \partial^{\alpha-\beta} w,
    \end{equation}
    where the hidden constant depends on $\alpha$, $\beta$ and $\gamma$.
\end{lemma}

We continue with the Sobolev embedding theorem.

\begin{lemma}\label{lem:embedding}
    Let $\Omega\subset\mathbb{R}^d$ be a bounded Lipschitz domain. Let also $p\in[1,\infty]$ and $p^\#\geq \max\{1, dp/(d+p)\}$ for $p\in[1,\infty)$, or $p^\#>d$ for $p=\infty$. Then, we have the continuous embedding $W^{1,p^\#}(\Omega)\hookrightarrow L^p(\Omega)$, i.e., there holds 
    \begin{equation}\label{embedding}
        \|v\|_{L^p(\Omega)} \lesssim \|v\|_{W^{1,p^\#}(\Omega)} \quad\forall v\in W^{1,p^\#}(\Omega);
    \end{equation}
    here, the hidden constant depends only on $\Omega$, $p$ and $p^\#$.
\end{lemma}

Last but not least, for splitting the norms of products of functions into products of norms, we will employ actions, based on H\"{o}lder's inequality, which reads as follows.

\begin{lemma}\label{lem:holder}
    Let $p\in[1,\infty]$ and $q,r\in[p,\infty]$, such that $1/q + 1/r\leq 1/p$, under the conventions $\tfrac{1}{0}=\infty$ and $\tfrac{1}{\infty}=0$. Then, we have
    \begin{equation}\label{holder}
        \|uvw\|_{L^p(\Omega)} \leq \|u\|_{L^q(\Omega)}\|v\|_{L^r(\Omega)}\|w\|_{L^t(\Omega)} \quad\forall u\in L^q(\Omega), \text{ } v\in L^r(\Omega), \text{ } w\in L^t(\Omega),
    \end{equation}
    where $t\in[p,\infty]$ is such that $1/q + 1/r + 1/t = 1/p$.
\end{lemma}

The above three lemmata --- together with the definition \eqref{W1p} of the Sobolev norms --- are the basis for the functions constituting the action space. For the function $\texttt{Simplify}()$, we will employ combinations of Lemma \ref{lem:embedding}, \eqref{W1p} and the following embedding theorem in Lebesgue spaces, which can be easily proved with an application of Lemma \ref{lem:holder}, with $v = w = 1$.

\begin{lemma}\label{lem:lebembed}
    Let $p\in[1,\infty)$ and $q \geq p$. Then, we have the continuous embedding $L^q(\Omega)\hookrightarrow L^p(\Omega)$, i.e., there holds 
    \begin{equation}\label{lebembed}
        \|v\|_{L^p(\Omega)} \lesssim \|v\|_{L^q(\Omega)} \quad\forall v\in L^q(\Omega);
    \end{equation}
    here, the hidden constant depends only on $\Omega$, $p$ and $q$.
\end{lemma}
\endgroup

\subsection{The state and action spaces.}\label{subsec:states}
We move on to the definition of the state and action spaces, to set up the implementation of Algorithm \ref{alg:proof} for the automated proof of \eqref{model}. First of all, for some generic multi-indices $\alpha_0,\alpha_1,\alpha_2,\alpha_3\in\mathbb{N}_0^d$, some nonnegative integers $\ell, \ell_1, \ell_2, \ell_3\in\mathbb{N}_0$ and some $q, q_1, q_2, q_3\in[1,\infty]$, we define the mappings $\|\partial^{\alpha_0}(\partial^{\alpha_1}(\cdot)\partial^{\alpha_2}(\cdot)\partial^{\alpha_3}(\cdot))\|_{W^{\ell,q}(\Omega)}:[C_0^\infty(\Omega)]^3\to[0,\infty)$ and $\|\partial^{\alpha_1}(\cdot)\|_{W^{\ell_1,q_1}(\Omega)}\|\partial^{\alpha_2}(\cdot)\|_{W^{\ell_2,q_2}(\Omega)}\|\partial^{\alpha_3}(\cdot)\|_{W^{\ell_3,q_3}(\Omega)}:[C_0^\infty(\Omega)]^3\to[0,\infty)$ via
\begin{equation*}
    \|\partial^{\alpha_0}(\partial^{\alpha_1}(\cdot)\partial^{\alpha_2}(\cdot)\partial^{\alpha_3}(\cdot))\|_{W^{\ell,q}(\Omega)}(u_1,u_2,u_3) := \|\partial^{\alpha_0}(\partial^{\alpha_1}u_1\partial^{\alpha_2}u_2\partial^{\alpha_3}u_3)\|_{W^{\ell,q}(\Omega)} \quad \forall u_1,u_2,u_3\in C_0^\infty(\Omega),
\end{equation*}
and
\begin{align*}
    \|\partial^{\alpha_1}(\cdot)&\|_{W^{\ell_1,q_1}(\Omega)}\|\partial^{\alpha_2}(\cdot)\|_{W^{\ell_2,q_2}(\Omega)}\|\partial^{\alpha_3}(\cdot)\|_{W^{\ell_3,q_3}(\Omega)}(u_1,u_2,u_3) \\
    &:= \|\partial^{\alpha_1}u_1\|_{W^{\ell_1,q_1}(\Omega)}\|\partial^{\alpha_2}u_2\|_{W^{\ell_2,q_2}(\Omega)}\|\partial^{\alpha_3}u_3\|_{W^{\ell_3,q_3}(\Omega)} \quad \forall u_1,u_2,u_3\in C_0^\infty(\Omega),
\end{align*}
while if $g$ and $h$ are any of the above mappings, we define the mappings $g+h:[C_0^\infty(\Omega)]^3\to[0,\infty)$ point-wise via
\begin{equation*}
    (g + h)(u_1,u_2,u_3) := g(u_1,u_2,u_3) + h(u_1,u_2,u_3) \quad \forall u_1,u_2,u_3\in C_0^\infty(\Omega)
\end{equation*}
and we define recursively the sum of more than two mappings. Then, the state space is defined by 
\begin{align}\label{statesob}
    \Sa := \Bigg\{ s:&[C_0^\infty(\Omega)]^3\to[0,\infty) \text{ } \Bigg| \text{ there exist } N_H,N\in\mathbb{N}_0, \text{ } \{k_i\}_{1\leq i \leq N},\{k_{ij}\}_{1\leq i \leq N_H}^{1\leq j\leq3}\subset\mathbb{N}_0, \notag \\
    &\{p_i\}_{1\leq i \leq N},\{p_{ij}\}_{1\leq i \leq N_H}^{1\leq j\leq3}\subset\Pa \text{ and } \{\alpha_{ij}\}_{1\leq i \leq N}^{0\leq j\leq3},\{\beta_{ij}\}_{1\leq i \leq N_H}^{1\leq j\leq3}\subset\mathbb{N}_0^d, \text{ such that } \notag \\
    &s = \sum_{i=1}^N \|\partial^{\alpha_{i0}}(\partial^{\alpha_{i1}}(\cdot)\partial^{\alpha_{i2}}(\cdot)\partial^{\alpha_{i3}}(\cdot))\|_{W^{k_i,p_i}(\Omega)} \notag \\
    &\qquad + \sum_{i=1}^{N_H}\|\partial^{\beta_{i1}}(\cdot)\|_{W^{k_{i1},p_{i1}}(\Omega)}\|\partial^{\beta_{i2}}(\cdot)\|_{W^{k_{i2},p_{i2}}(\Omega)}\|\partial^{\beta_{i3}}(\cdot)\|_{W^{k_{i3},p_{i3}}(\Omega)} \Bigg\},
\end{align}
under the convention that sums from 1 to 0 are equal to zero. Here, $\Pa\subset[1,\infty]$ is a suitably selected subset. The first choice that one might come up with, would be $\Pa = [1,\infty]$; however, in that case, some states admit uncountably many any H\"{o}lder actions; for example, a state containing an admissible $L^p$ product term with $p<\infty$; the latter makes the implementation of Algorithm \ref{alg:proof} impractical. At the cost of skipping some inequalities that would lead to the desired proof, an admissible finite subset $\Pa$, should be such that {\em for all $s\in\Sa$ and $f\in\A_s$, the Lebesgue exponents of $f(s)$ still lie in $\Pa$}.

We equip the state space $\Sa$ with the preorder $\preceq$, defined by 
\begin{equation}\label{deforder}
    s_1 \preceq s_2 :\Leftrightarrow s_1(u_1, u_2, u_3) \lesssim s_2(u_1, u_2, u_3) \quad \forall u_1, u_2, u_3\in C_0^\infty(\Omega).
\end{equation}

Now that the state space and the preorder are in place, one can easily deduce that the initial state $s_\init$ and the target state $s_\target$ from the abstract problem are defined by 
\begin{equation}\label{init}
    s_\init := \|\partial^{\vec{0}}(\partial^{\vec{0}}(\cdot)\partial^{\vec{0}}(\cdot)\partial^{\vec{0}}(\cdot))\|_{W^{k,p}(\Omega)}
\end{equation}
and 
\begin{equation}\label{targ}
    s_\target := \|\partial^{\vec{0}}(\cdot)\|_{W^{\ell_1,q_1}(\Omega)}\|\partial^{\vec{0}}(\cdot)\|_{W^{\ell_2,q_2}(\Omega)}\|\partial^{\vec{0}}(\cdot)\|_{W^{\ell_3,q_3}(\Omega)},
\end{equation}
where $\vec{0}$ is the zero multi-index, i.e., $\partial^{\vec{0}}$ is the identity operator.

Moreover, the initial, terminal and target state sets are defined by
\begin{equation*}
    \Sa_\init := \left\{ \|\partial^{\vec{0}}(\partial^{\vec{0}}(\cdot)\partial^{\vec{0}}(\cdot)\partial^{\vec{0}}(\cdot))\|_{W^{\ell,q}(\Omega)}: \text{ } \ell\in\mathbb{N}_0, \text{ } q\in\Pa \right\},
\end{equation*}
\begin{equation*}
    \Sa_\term := \left\{ \|\partial^{\vec{0}}(\cdot)\|_{W^{\ell_1,r_1}(\Omega)}\|\partial^{\vec{0}}(\cdot)\|_{W^{\ell_2,r_2}(\Omega)}\|\partial^{\vec{0}}(\cdot)\|_{W^{\ell_3,r_3}(\Omega)}: \text{ } r_1,r_2,r_3\in\Pa \right\},
\end{equation*}
and 
\begin{equation*}
    \Sa(s_\target) := \left\{ \|\partial^{\vec{0}}(\cdot)\|_{W^{\ell_1,r_1}(\Omega)}\|\partial^{\vec{0}}(\cdot)\|_{W^{\ell_2,r_2}(\Omega)}\|\partial^{\vec{0}}(\cdot)\|_{W^{\ell_3,r_3}(\Omega)}: \text{ } r_i \leq q_i, \text{ } i=1,2,3 \right\}\cap\Sa_\term.
\end{equation*}

We now move on to the definition of the action space. First, we will give the definitions of the actions for an arbitrary 
\begin{align*}
    s = &\sum_{i=1}^N \|\partial^{\alpha_{i0}}(\partial^{\alpha_{i1}}(\cdot)\partial^{\alpha_{i2}}(\cdot)\partial^{\alpha_{i3}}(\cdot))\|_{W^{k_i,p_i}(\Omega)} \\
    &\quad + \sum_{i=1}^{N_H}\|\partial^{\beta_{i1}}(\cdot)\|_{W^{k_{i1},p_{i1}}(\Omega)}\|\partial^{\beta_{i2}}(\cdot)\|_{W^{k_{i2},p_{i2}}(\Omega)}\|\partial^{\beta_{i3}}(\cdot)\|_{W^{k_{i3},p_{i3}}(\Omega)},
\end{align*}
and the domain $\mathrm{Dom}(f)$ of each action $f$ will be given right after the definition. The first action considered, chooses a term of $s$ and expands the Sobolev norm into the sum of the Lebesgue norms of its derivatives, as per \eqref{W1p}. In particular, for $1\leq j \leq M$, $M\in\mathbb{N}$, we define the action $f_\mathrm{SN}^{(j,M)}$ via
\begin{align}\label{act:seminrm}
    f_\mathrm{SN}^{(j,M)}(s) := &\sum_{\substack{i=1 \\ i \neq j}}^N \|\partial^{\alpha_{i0}}(\partial^{\alpha_{i1}}(\cdot)\partial^{\alpha_{i2}}(\cdot)\partial^{\alpha_{i3}}(\cdot))\|_{W^{k_i,p_i}(\Omega)} + \sum_{|\alpha|\leq k_j}\|\partial^{\alpha_{j0} + \alpha}(\partial^{\alpha_{j1}}(\cdot)\partial^{\alpha_{j2}}(\cdot)\partial^{\alpha_{j3}}(\cdot))\|_{L^{p_j}(\Omega)} \notag \\
    &\qquad + \sum_{i=1}^{N_H}\|\partial^{\beta_{i1}}(\cdot)\|_{W^{k_{i1},p_{i1}}(\Omega)}\|\partial^{\beta_{i2}}(\cdot)\|_{W^{k_{i2},p_{i2}}(\Omega)}\|\partial^{\beta_{i3}}(\cdot)\|_{W^{k_{i3},p_{i3}}(\Omega)},
\end{align}
while its domain is given by
\begin{equation}\label{dom:seminrm}
    \mathrm{Dom}(f_\mathrm{SN}^{(j,M)}) := \left\{ s\in\Sa: \text{ } N = M > 0, \text{ } k_j > 0 \right\},
\end{equation}
i.e., it is applied to states including sums of norms of products with exactly $M$ terms, if the respective term has positive Sobolev order, otherwise the action is not applicable. There is a subtle issue in the above definition, as well as the definitions of the rest of the actions; if we write the same state $s$ with different ordering, then $f_\mathrm{SN}^{(j,M)}$ would take a different value, so it is not well-defined. For that reason, we assume that the $j$-terms are suitably sorted, so that the issue is rectified. Moreover, we also assume that no duplicate terms are present. For example, the state 
\begin{equation*}
     \|\partial^{\vec{0}}(\partial^{(1,1,1)}(\cdot)\partial^{(0,1,0)}(\cdot)\partial^{(0,0,1)}(\cdot))\|_{W^{1,3}(\Omega)} + \|\partial^{\vec{0}}(\partial^{(1,1,1)}(\cdot)\partial^{(0,1,0)}(\cdot)\partial^{(0,0,1)}(\cdot))\|_{W^{1,3}(\Omega)}
\end{equation*}
is assumed to be written as $\|\partial^{\vec{0}}(\partial^{(1,1,1)}(\cdot)\partial^{(0,1,0)}(\cdot)\partial^{(0,0,1)}(\cdot))\|_{W^{1,3}(\Omega)}$, since they are identical up to a multiplicative constant; both assumptions can be enforced at the respective codes in a straightforward fashion.

We continue with the action $f_\mathrm{L}^{(j,M)}$ that chooses a term of $s$ and applies the Leibniz rule \eqref{leibniz}, defined for $1\leq j \leq M$, $M\in\mathbb{N}$ via
\begin{align}\label{act:leibniz}
    f_\mathrm{L}^{(j,M)}(s) := &\sum_{\substack{i=1 \\ i \neq j}}^N \|\partial^{\alpha_{i0}}(\partial^{\alpha_{i1}}(\cdot)\partial^{\alpha_{i2}}(\cdot)\partial^{\alpha_{i3}}(\cdot))\|_{W^{k_i,p_i}(\Omega)} \notag \\
    &\qquad + \sum_{\beta\leq\alpha_{j0}}\sum_{\gamma\leq\beta}\|\partial^{\vec{0}}(\partial^{\alpha_{j1}+\gamma}(\cdot)\partial^{\alpha_{j2}+\beta-\gamma}(\cdot)\partial^{\alpha_{j3}+\alpha_{j0}-\beta}(\cdot))\|_{W^{k_j,p_j}(\Omega)} \notag \\
    &\qquad + \sum_{i=1}^{N_H}\|\partial^{\beta_{i1}}(\cdot)\|_{W^{k_{i1},p_{i1}}(\Omega)}\|\partial^{\beta_{i2}}(\cdot)\|_{W^{k_{i2},p_{i2}}(\Omega)}\|\partial^{\beta_{i3}}(\cdot)\|_{W^{k_{i3},p_{i3}}(\Omega)},
\end{align}
with domain
\begin{equation}\label{dom:leibniz}
    \mathrm{Dom}(f_\mathrm{L}^{(j,M)}) := \left\{ s\in\Sa: \text{ } N = M > 0, \text{ } \alpha_{j0} \neq \vec{0} \right\},
\end{equation}
since if $\alpha_{j0} = \vec{0}$, then there is nothing to expand.

The most critical action is $f_\mathrm{H}^{(j,M,q,q')}$, with $1\leq j \leq M$, $M\in\mathbb{N}$, by
and $q,q'\in\Pa$, given by
\begin{align}\label{act:holder}
    f_\mathrm{H}^{(j,M,q,q')}(s) := &\sum_{\substack{i=1 \\ i \neq j}}^N \|\partial^{\alpha_{i0}}(\partial^{\alpha_{i1}}(\cdot)\partial^{\alpha_{i2}}(\cdot)\partial^{\alpha_{i3}}(\cdot))\|_{W^{k_i,p_i}(\Omega)} \notag \\
    &\qquad + \sum_{i=1}^{N_H}\|\partial^{\beta_{i1}}(\cdot)\|_{W^{k_{i1},p_{i1}}(\Omega)}\|\partial^{\beta_{i2}}(\cdot)\|_{W^{k_{i2},p_{i2}}(\Omega)}\|\partial^{\beta_{i3}}(\cdot)\|_{W^{k_{i3},p_{i3}}(\Omega)} \notag \\
    &\qquad + \|\partial^{\alpha_{j1}}(\cdot)\|_{L^q(\Omega)}\|\partial^{\alpha_{j2}}(\cdot)\|_{L^{q'}(\Omega)}\|\partial^{\alpha_{j3}}(\cdot)\|_{L^{q''}(\Omega)},
\end{align}
where 
\begin{equation*}
    \frac{1}{q} + \frac{1}{q'} + \frac{1}{q''} = \frac{1}{p}, \text{ } \frac{1}{\infty} = 0.
\end{equation*}
The domain is defined by
\begin{equation}\label{dom:holder}
    \mathrm{Dom}(f_\mathrm{H}^{(j,M,q,q')}) := \left\{ s\in\Sa: \text{ } N = M > 0, \text{ } 1/q + 1/q' \leq 1/p_j, \text{ }  \alpha_{j0} = \vec{0}, \text{ } k_j = 0 \right\}.
\end{equation}
This domain is chosen, so that the assumptions of Lemma \ref{lem:holder} hold.

It remains to define the action that applies the Sobolev embedding \eqref{embedding}; however, unlike the actions defined above, it can be applied both for norms of products and products of norms, so we split it into two different types of actions, depending on where it should be applied to. For norms of products, we define the corresponding action $f_\mathrm{EM}^{(j,M)}$, $1\leq j \leq M$, $M\in\mathbb{N}$, by
\begin{align}\label{act:embedNS}
    f_\mathrm{EM}^{(j,M)}(s) := &\sum_{\substack{i=1 \\ i \neq j}}^N \|\partial^{\alpha_{i0}}(\partial^{\alpha_{i1}}(\cdot)\partial^{\alpha_{i2}}(\cdot)\partial^{\alpha_{i3}}(\cdot))\|_{W^{k_i,p_i}(\Omega)} \notag \\
    &\qquad + \sum_{i=1}^{N_H}\|\partial^{\beta_{i1}}(\cdot)\|_{W^{k_{i1},p_{i1}}(\Omega)}\|\partial^{\beta_{i2}}(\cdot)\|_{W^{k_{i2},p_{i2}}(\Omega)}\|\partial^{\beta_{i3}}(\cdot)\|_{W^{k_{i3},p_{i3}}(\Omega)} \notag \\
    &\qquad + \|\partial^{\alpha_{j0}}(\partial^{\alpha_{j1}}(\cdot)\partial^{\alpha_{j2}}(\cdot)\partial^{\alpha_{j3}}(\cdot))\|_{W^{k_j + 1,p_j^*}(\Omega)},
\end{align}
where for any $p\in[1,\infty)$, we denote by $p^* = \max\{1,dp/(d+p)\}$ and $\infty^* = d + \delta$ for some fixed pre-assigned $\delta>0$. For products of norms, we define the action $f_\mathrm{EM}^{(j,n,M)}$, $1\leq j \leq M$, $M\in\mathbb{N}$, $n=1,2,3$, via
\begin{align}\label{act:embedS}
    f_\mathrm{EM}^{(j,n,M)}(s) := &\sum_{i=1}^N \|\partial^{\alpha_{i0}}(\partial^{\alpha_{i1}}(\cdot)\partial^{\alpha_{i2}}(\cdot)\partial^{\alpha_{i3}}(\cdot))\|_{W^{k_i,p_i}(\Omega)} \notag \\
    &\qquad + \sum_{\substack{i=1 \\ i \neq j}}^{N_H}\|\partial^{\beta_{i1}}(\cdot)\|_{W^{k_{i1},p_{i1}}(\Omega)}\|\partial^{\beta_{i2}}(\cdot)\|_{W^{k_{i2},p_{i2}}(\Omega)}\|\partial^{\beta_{i3}}(\cdot)\|_{W^{k_{i3},p_{i3}}(\Omega)} \notag \\
    &\qquad + \|\partial^{\beta_{jn}}(\cdot)\|_{W^{k_{jn}+1,p_{jn}^*}(\Omega)}\prod_{m\neq n}\|\partial^{\beta_{jm}}(\cdot)\|_{W^{k_{jm},p_{jm}}(\Omega)}.
\end{align}
The corresponding domains are
\begin{equation}\label{dom:embedNS}
    \mathrm{Dom}(f_\mathrm{EM}^{(j,M)}) := \left\{ s\in\Sa: \text{ } N = M > 0, \text{ } |\alpha_{j0}| + |\alpha_{jm}| + k_j < \ell_m, \text{ } m=1,2,3 \right\},
\end{equation}
and 
\begin{equation}\label{dom:embedS}
    \mathrm{Dom}(f_\mathrm{EM}^{(j,n,M)}) := \left\{ s\in\Sa: \text{ } N_H = M > 0, \text{ } |\beta_{jn}| + k_{jn} < \ell_n \right\},
\end{equation}
where $\ell_m$ are the given Sobolev indices from \eqref{model}. The constraints $|\alpha_{j0}| + |\alpha_{jm}| + k_j < \ell_m$ and $|\beta_{jn}| + k_{jn} < \ell_n$ are enforced, so that Sobolev embeddings are not applied when the derivative orders exceed the prescribed ones in \eqref{model}.

Then, the action space $\A$ is defined by
\begin{equation}\label{actspace}
    \A := \left\{f_\mathrm{SN}^{(j,M)}, f_\mathrm{L}^{(j,M)}, f_\mathrm{H}^{(j,M,q,q')}, f_\mathrm{EM}^{(j,M)}, f_\mathrm{EM}^{(j,n,M)}: \text{ } 1\leq j \leq M, \text{ } M\in\mathbb{N}, \text{ } q,q'\in\Pa, \text{ } 1\leq n \leq 3\right\}.
\end{equation}

\subsection{The function \texttt{Simplify}().}\label{subsec:simpl}
A crucial step for the implementation of Algorithm \ref{alg:proof} in problem \eqref{model} is the application of the function $\texttt{Simplify}():\Da_\mathrm{S}\to\Sa$, for a suitable $\Da_\mathrm{S}\subset\Sa$. This is the case, because, if for example, there are terms in a given state $s$, that can be absorbed by others, then a suitable simplification would effectively narrow down the set of available actions, which in turn, would exclude unnecessary trials in the MCTS algorithm. In this model problem, the function $\texttt{Simplify}()$ is designed to accomplish the two following goals.
\begin{itemize}
    \item {\bf Bound seminorms by norms.} Since the available actions for products of norms only involve a Sobolev embedding in one of the components, then a term of the form 
    \begin{equation*}
        \|\partial^{\beta_{i1}}u_1\|_{W^{k_{i1},p_{i1}}(\Omega)}\|\partial^{\beta_{i2}}u_2\|_{W^{k_{i2},p_{i2}}(\Omega)}\|\partial^{\beta_{i3}}u_3\|_{W^{k_{i3},p_{i3}}(\Omega)}
    \end{equation*}
    is unnecessary, so bounding it by
    \begin{equation*}
        \|u_1\|_{W^{k_{i1}+|\beta_{i1}|,p_{i1}}(\Omega)}\|u_2\|_{W^{k_{i2}+|\beta_{i2}|,p_{i2}}(\Omega)}\|u_3\|_{W^{k_{i3}+|\beta_{i3}|,p_{i3}}(\Omega)}
    \end{equation*}
    simplifies the expression and may also create duplicates that would then be deleted, thus reducing the number $N_H$ of terms.
    \item {\bf Absorb weaker terms.} Throughout the implementation of Algorithm \ref{alg:proof}, it will be also useful to absorb some terms from stronger ones, e.g., replacing 
    \begin{equation*}
        \|u_1\partial^{(0,1,0)}u_2u_3\|_{H^1(\Omega)} + \|u_1\partial^{(0,1,0)}u_2u_3\|_{L^5(\Omega)} 
    \end{equation*}
    by the first term for $d\leq 3$; this would result in a possibly non-negligible reduction of terms.
\end{itemize}

To be more precise, we will present pseudocodes for both components of the function $\texttt{Simplfy}()$. First of all, we define the set $\Da_{\mathrm{BN}}\subset\Sa$ by
\begin{equation*}
    \Da_{\mathrm{BN}} := \left\{ s\in\Sa: \text{ } N_H>0 \text{ and there exist } 1\leq i\leq N_H \text{ and } 1\leq j \leq 3, \text{ such that } \beta_{ij}\neq\vec{0} \right\}.
\end{equation*}
Then, the function $\texttt{BoundByNorm}()$ takes inputs from $\Da_{\mathrm{BN}}$ and extracts outputs in $\Sa$. The definition of $\Da_{\mathrm{BN}}$ means that if a state consists of products of norms and there is at least one derivative of positive order in one of the norms, then the state is admissible for the function. The precise pseudocode is presented in Algorithm \ref{alg:bbn}.

\begin{algorithm}[ht]
\caption{Bounding a seminorm by the Sobolev norm.}
\label{alg:bbn}
\footnotesize

\noindent
\vspace{0pt}
\begin{algorithmic}
\Function{\texttt{BoundByNorm}}{$s$}
    \State $s_1 \gets \sum_{i=1}^{N_H}\|\partial^{\vec{0}}(\cdot)\|_{W^{k_{i1} + |\beta_{i1}|,p_{i1}}(\Omega)}\|\partial^{\vec{0}}(\cdot)\|_{W^{k_{i2} + |\beta_{i2}|,p_{i2}}(\Omega)}\|\partial^{\vec{0}}(\cdot)\|_{W^{k_{i3} + |\beta_{i3}|,p_{i3}}(\Omega)}$
    \State $s_2 \gets \sum_{i=1}^N\|\partial^{\alpha_{i0}}(\partial^{\alpha_{i1}}(\cdot)\partial^{\alpha_{i2}}(\cdot)\partial^{\alpha_{i3}}(\cdot))\|_{W^{k_i,p_i}(\Omega)}$
    \State \Return $s_1 + s_2$
\EndFunction
\end{algorithmic}

\end{algorithm}

Now, for the second goal of $\texttt{Simplify}()$, we consider a function $\texttt{AbsorbWeaker}()$, which essentially checks if there are any continuous embeddings between norms of the same functions; the criteria for deciding whether there are such embeddings are Lemmata \ref{lem:embedding}, \ref{lem:lebembed}. In particular, if we have two terms $\|w\|_{W^{\ell,q}(\Omega)}$ and $\|w\|_{W^{m,r}(\Omega)}$ (where $w$ could either be a product of functions, or just a derivative of one of the $u_i$'s), then, if $\ell=m$ and $r>q$ (without loss of generality), we have the embedding $W^{m,r}(\Omega)\hookrightarrow W^{\ell,q}(\Omega)$, as per Lemma \ref{lem:lebembed}. On the other hand, if $\ell < m$, then one has to check if consecutive applications of Lemma \ref{lem:embedding} show that $r$ is such that the embedding also holds in this case. For example, if $m=\ell+1$, then the embedding holds if $r\geq\max\{1,dq/(d+q)\}$, if $q\in[1,\infty)$ (or $r>d$ if $q=\infty$).

The domain of the function $\texttt{AbsorbWeaker}()$ is then defined via
\begin{align*}
    \Da_{\mathrm{AW}}^{(1)} &:= \left\{ s\in\Sa: \text{ } \exists 1\leq i,j\leq N, \text{ s.t. } \alpha_{i\ell} = \alpha_{j\ell} \text{ for all } 0\leq\ell\leq3 \text{ and } W^{k_i,p_i}(\Omega)\hookrightarrow W^{k_j,p_j}(\Omega) \right\}, \\
    \Da_{\mathrm{AW}}^{(2)} &:= \left\{ s\in\Sa: \text{ } \exists 1\leq i,j\leq N_H, \text{ } 1\leq\ell\leq3 \text{ s.t. } \beta_{i\ell} = \beta_{j\ell} \text{ and } W^{k_{i\ell},p_{i\ell}}(\Omega)\hookrightarrow W^{k_{j\ell},p_{j\ell}}(\Omega) \right\}, \\
    \Da_{\mathrm{AW}} &:= \Da_{\mathrm{AW}}^{(1)} \cup \Da_{\mathrm{AW}}^{(2)}.
\end{align*}
In other words, a state is admissible for $\texttt{AbsorbWeaker}()$, if there exists at least one pair of norms of the exact same functions, such that there is a continuous embedding between the underlying spaces. The function $\texttt{AbsorbWeaker}()$ is presented in Algorithm \ref{alg:aw}.

\begin{algorithm}[ht]
\caption{Absorbing weaker terms.}
\label{alg:aw}
\footnotesize

\noindent
\vspace{0pt}
\begin{algorithmic}
\Function{\texttt{AbsorbWeaker}}{$s$}
    \For{$i=1,\dotso,N_H$}
        \For{$j=1,\dotso,N_H$}
            \For{$\ell=1,2,3$}
                \If{$\beta_{i\ell} = \beta_{j\ell}$ {\bf and} $W^{k_{i\ell},p_{i\ell}}(\Omega)\hookrightarrow W^{k_{j\ell},p_{j\ell}}(\Omega)$}
                    \State $k_{j\ell}\gets k_{i\ell}$; $p_{j\ell} \gets p_{i\ell}$
                \EndIf
            \EndFor
        \EndFor
    \EndFor

    \For{$i=1,\dotso,N$}
        \For{$j=1,\dotso,N$}
            \If{$\alpha_{i\ell} = \alpha_{j\ell}$ $\forall 0\leq\ell\leq3$ {\bf and} $W^{k_i,p_i}(\Omega)\hookrightarrow W^{k_j,p_j}(\Omega)$}
                \State $k_j\gets k_i$; $p_j \gets p_i$
            \EndIf
        \EndFor
    \EndFor

    \State $s_1 \gets \sum_{i=1}^{N_H}\|\partial^{\beta_{i1}}(\cdot)\|_{W^{k_{i1},p_{i1}}(\Omega)}\|\partial^{\beta_{i2}}(\cdot)\|_{W^{k_{i2},p_{i2}}(\Omega)}\|\partial^{\beta_{i3}}(\cdot)\|_{W^{k_{i3},p_{i3}}(\Omega)}$
    \State $s_2 \gets \sum_{i=1}^N\|\partial^{\alpha_{i0}}(\partial^{\alpha_{i1}}(\cdot)\partial^{\alpha_{i2}}(\cdot)\partial^{\alpha_{i3}}(\cdot))\|_{W^{k_i,p_i}(\Omega)}$
    \State \Return $s_1 + s_2$
\EndFunction
\end{algorithmic}

\end{algorithm}

The domain of $\texttt{Simplify}()$ is then
\begin{equation*}
    \Da_{\mathrm{S}} := \Da_{\mathrm{BN}} \cup \Da_{\mathrm{AW}},
\end{equation*}
and the function is presented in Algorithm \ref{alg:sim}.

\begin{algorithm}[ht]
\caption{Simplification of a state.}
\label{alg:sim}
\footnotesize

\noindent
\vspace{0pt}
\begin{algorithmic}
\Function{\texttt{Simplify}}{$s$}
    \If{$s\in\Da_{\mathrm{AW}}$}
        \State $s\gets \Call{\texttt{BoundByNorm}}{s}$
    \EndIf
    \If{$s\in\Da_{\mathrm{BN}}$}
        \State $s\gets \Call{\texttt{AbsorbWeaker}}{s}$
    \EndIf
    \State \Return $s$
\EndFunction
\end{algorithmic}
\end{algorithm}

\begin{remark}\label{rem:term}
    The application of the function $\texttt{Simplify}()$ is critical for obtaining terminal states. In particular, after suitable applications of the actions (either in the simulations of Algorithm \ref{alg:mcts} or the main proof in Algorithm \ref{alg:proof}), one is expected to arrive at an ``almost'' terminal state of the form
    \begin{equation*}
        \sum_{i=1}^{N_H}\|\partial^{\beta_{i1}}(\cdot)\|_{W^{k_{i1},p_{i1}}(\Omega)}\|\partial^{\beta_{i2}}(\cdot)\|_{W^{k_{i2},p_{i2}}(\Omega)}\|\partial^{\beta_{i3}}(\cdot)\|_{W^{k_{i3},p_{i3}}(\Omega)},
    \end{equation*}
    with $|\beta_{ij}| + k_{ij} = \ell_j$, where $\ell_j$ is from \eqref{model}. Then, one can easily check that $\texttt{Simplify}()$ transforms the above state into 
    \begin{equation*}
        \|\partial^{\vec{0}}(\cdot)\|_{W^{\ell_1,r_1}(\Omega)}\|\partial^{\vec{0}}(\cdot)\|_{W^{\ell_2,r_2}(\Omega)}\|\partial^{\vec{0}}(\cdot)\|_{W^{\ell_3,r_3}(\Omega)}, \text{ } r_j = \max_{1\leq i \leq N_H}p_{ij},
    \end{equation*}
    which is, in fact, a terminal state. 
\end{remark}

\subsection{The reward.}\label{subsec:reward}
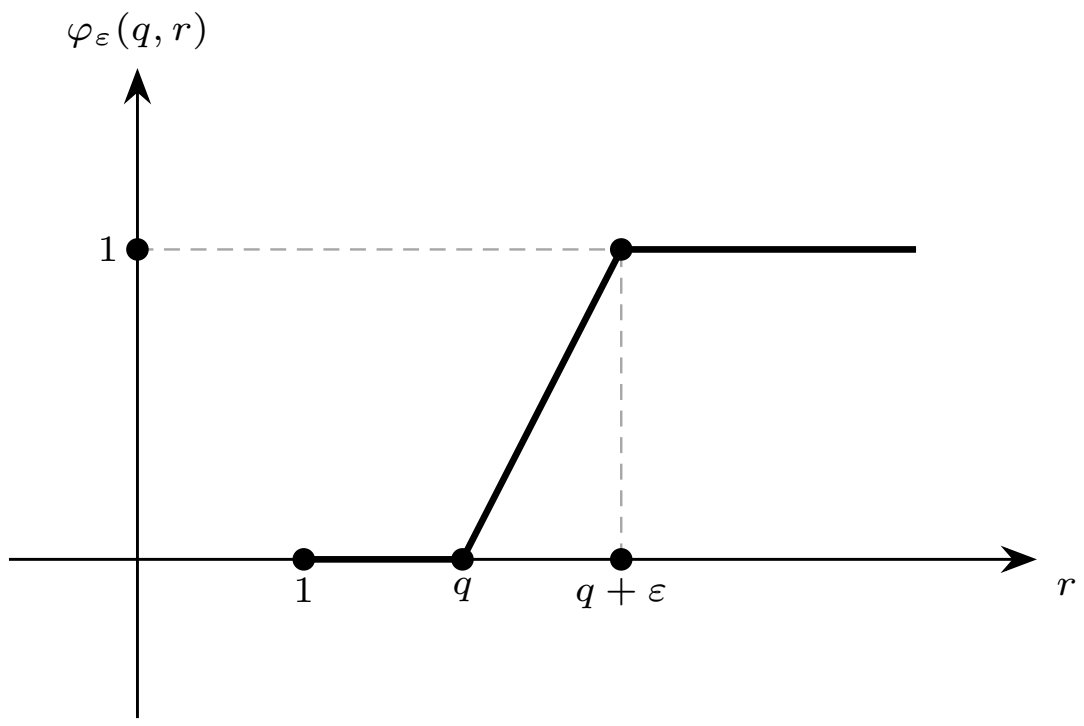
\begin{figure}[ht]
\centering
\begin{tikzpicture}[
        x=1cm,y=1cm,
        axis/.style={-{Stealth[length=2.4mm]}, line width=0.55pt},
        guide/.style={densely dashed, line width=0.45pt, gray!70},
        graph/.style={line width=1.25pt, black},
        tickdot/.style={circle, fill=black, inner sep=1.5pt},
        every node/.style={font=\scriptsize}
    ]
        \coordinate (O) at (0,0);
        \coordinate (Yone) at (0,2.05);
        \coordinate (Xone) at (1.10,0);
        \coordinate (Xq) at (2.15,0);
        \coordinate (Xqe) at (3.20,0);
        \coordinate (Kink) at (3.20,2.05);
        \coordinate (Right) at (5.15,2.05);

        \draw[axis] (-0.85,0) -- (5.95,0) node[below right] {$r$};
        \draw[axis] (0,-1.05) -- (0,3.25) node[above] {$\varphi_\varepsilon(q,r)$};

        \draw[guide] (0,2.05) -- (3.20,2.05);
        \draw[guide] (3.20,0) -- (3.20,2.05);

        \draw[graph] (1.10,0) -- (2.15,0);
        \draw[graph] (2.15,0) -- (3.20,2.05);
        \draw[graph] (3.20,2.05) -- (5.15,2.05);

        \node[tickdot] at (0,2.05) {};
        \node[tickdot] at (1.10,0) {};
        \node[tickdot] at (2.15,0) {};
        \node[tickdot] at (3.20,0) {};
        \node[tickdot] at (3.20,2.05) {};

        \node[left] at (0,2.05) {$1$};
        \node[below] at (1.10,0) {$1$};
        \node[below] at (2.15,0) {$q$};
        \node[below] at (3.20,0) {$q+\varepsilon$};
    \end{tikzpicture}%
    \caption{The graph of $\varphi_\varepsilon(q,\cdot)$ for fixed $\varepsilon>0$ and $q\in[1,\infty)$.}
    \label{fig:varphi}
\end{figure}

It remains to define the reward function for the MCTS algorithm. First of all, for a fixed threshold $\varepsilon>0$, we define a function $\varphi_\varepsilon:[1,\infty]^2\to[0,1]$ by
\begin{equation}\label{varphi}
    \varphi_\varepsilon(q,r) := \chi_{[q+\varepsilon,\infty]}(r) + \frac{r-q}{\varepsilon}\chi_{[q,q+\varepsilon]}(r), \text{ } q,r\in[1,\infty],
\end{equation}
under the convention $\infty - \infty = \infty\cdot0 = 0$, where $\chi_A$ is the standard characteristic function of a set $A\subset[1,\infty]$. One can easily check that for a fixed $q\in[1,\infty]$, $\varphi_\varepsilon(q,\cdot)$ is a continuous, piecewise linear function; see, Figure \ref{fig:varphi} for a graph.

The reward function $\Ra:\Sa_\term\to[0,1]$ is then defined for any terminal state
\begin{equation*}
    s=\|\partial^{\vec{0}}(\cdot)\|_{W^{\ell_1,r_1}(\Omega)}\|\partial^{\vec{0}}(\cdot)\|_{W^{\ell_2,r_2}(\Omega)}\|\partial^{\vec{0}}(\cdot)\|_{W^{\ell_3,r_3}(\Omega)}
\end{equation*}
via
\begin{equation}\label{reward}
    \Ra(s) := 1 - \frac{1}{3}\sum_{j=1}^3 \varphi_\varepsilon(q_j,r_j).
\end{equation}

The above reward function is chosen in order to satisfy the following.
\begin{itemize}
    \item If $s\in\Sa(s_\target)$ (i.e., $s$ leads to the desired upper bound), then $r_j\leq q_j$ for all $j$ and hence, $\varphi_\varepsilon(q_j,r_j)=0$, leading to $\Ra(s)=1$; this means that such a state $s$ gets the maximum reward.
    \item On the other hand, if $s\notin\Sa(s_\target)$ and $r_j>q_j + \varepsilon$ for all $j$, then the terminal state $s$ represents a much stronger upper bound than the desired one. Thus, the minimum reward is assigned to $s$, i.e., $\Ra(s) = 0$.
    \item In any other case in between the above two extremes, e.g., if one of the $r_j$'s is larger than the corresponding $q_j$, or if all of them are larger, but are still within the threshold $\varepsilon$, etc., then the assigned reward satisfies $\Ra(s)\in(0,1)$. In this case, the root child leading to $s$ is still eligible for getting more chances to be selected, even though it did not get the maximum reward. This prevents the exclusion of a potentially ``promising'' state that did not initially result in sufficiently succesful random simulation paths.
\end{itemize}

\section{Benchmark results}\label{sec:benchmark}
We consider two experiments for the implementation of Algorithm \ref{alg:proof} in problem \eqref{model}. In both experiments, we set $d=3$ and $\delta=0.3$ for the action $f_\mathrm{EM}^{(j,M)}$ when the respective Lebesgue exponent equals $\infty$, i.e., $\infty^* = 3.3$. Moreover, the set of Lebesgue exponents $\Pa$ is defined via
\begin{equation*}
    \Pa := \left\{ \frac{33}{k}: \text{ } k = 1,\dotso,33 \right\}\cup\{\infty\},
\end{equation*}
so that for all $s\in\Sa$, $f\in\A_s$, the Lebesgue exponents in $f(s)$ still lie in $\Pa$. The penalty parameter in the UCB-function is selected as $\sigma=1$ and the threshold $\varepsilon$ of the function $\varphi_\varepsilon$ from \eqref{varphi} --- determining the reward --- is set $\varepsilon=0.1$.

\subsection{A simple example.}\label{subsec:simple}
We first consider the problem: show that for all $u,v,w\in C^\infty_0(\Omega)$,
\begin{equation*}
    \|uvw\|_{H^1(\Omega)} \lesssim \|u\|_{W^{1,5}(\Omega)}\|v\|_{W^{1,5}(\Omega)}\|w\|_{W^{1,3}(\Omega)}.
\end{equation*}
The proof of the above estimate is successful, with number of MCTS iterations $n_\MCTS = 50000$; since the proof is long, it is not included in the paper at hand, and we refer to the \href{https://github.com/pparaschis/MCTS-proof-automation}{\texttt{github} repository} for the \texttt{python} codes and the \texttt{.pdf} output of the proof.

\subsection{Boundedness of a trilinear form related to a MHD system.}\label{subsec:mhd}
The second experiment is motivated by the solvability study of a system of nonlinear PDEs, related to magnetohydrodynamics (MHD). The system reads: find $\vec{u}:\Omega\to\mathbb{R}^3$, $\vec{B}:\Omega\to\mathbb{R}^3$, $p:\Omega\to\mathbb{R}$, such that 
\begin{equation}\label{MHD}
    \begin{aligned}
        -\frac{1}{M^2}\Delta\vec{u} + \frac{1}{N}(\vec{u}\cdot\nabla)\vec{u} + \nabla p - \frac{1}{R_m}(\nabla\times\vec{B})\times\vec{B} &= \vec{f} \text{ in } \Omega, \\
        \frac{1}{R_m}\nabla\times(\nabla\times\vec{B}) - \nabla\times(\vec{u}\times\vec{B}) &= \vec{0} \text{ in } \Omega, \\
        \nabla\cdot\vec{u} = \nabla\cdot\vec{B} &= 0 \text{ in } \Omega, \\
        \vec{u} &= \vec{0} \text{ on } \partial\Omega, \\
        \vec{B}\cdot\vec{n} &= 0 \text{ on } \partial\Omega, \\
        \frac{1}{R_m}(\nabla\times\vec{B})\times\vec{n} - (\vec{u}\times\vec{B})\times\vec{n} &= \vec{0} \text{ on } \partial\Omega.
    \end{aligned}
\end{equation}
Here, $\vec{u}$ is the velocity field, $\vec{B}$ is the magnetic field, $p$ is the pressure, $M$, $N$ and $R_m$ are the Hartman number, iteration parameter and magnetic Reynolds number, respectively, while $\vec{f}$ is the forcing term and $\vec{n}$ is the outward unit normal on $\partial\Omega$; for the proof of existence of a unique solution under certain assumptions, see, e.g., \cite{Gunz1991}.

Consider the spaces 
\begin{align*}
    \vec{H}^1_0(\Omega) &:= \{\vec{v}\in [H^1(\Omega)]^3: \text{ } \vec{v} = \vec{0} \text{ on } \partial\Omega\}, \\
    \vec{H}^1_\perp(\Omega) &:= \{\vec{v}\in [H^1(\Omega)]^3: \text{ } \vec{v} \perp \vec{n} \text{ on } \partial\Omega\}, \\
    L^2_0(\Omega) &:= \left\{v\in L^2(\Omega): \text{ } \int_\Omega v\d \vec{x} = 0 \right\}.
\end{align*}
Then, the solution space of problem \eqref{MHD} is defined via
\begin{equation*}
    \vec{W} := \vec{V} \times L^2_0(\Omega), \text{ } \vec{V} := \vec{H}^1_0(\Omega) \times \vec{H}^1_\perp(\Omega).
\end{equation*}

For the weak formulation of \eqref{MHD}, we employ the bilinear and trilinear forms $b:\vec{H}^1_0(\Omega)\times L^2_0(\Omega)\to\mathbb{R}$, $a_0:\vec{V}\times\vec{V}\to\mathbb{R}$ and $a_1:\vec{V}\times\vec{V}\times\vec{V}\to\mathbb{R}$, defined by
\begin{equation}\label{a0}
    a_0((\vec{u},\vec{B}), (\vec{v},\vec{C})) := \int_\Omega \left( \frac{1}{M^2}\nabla\vec{u} : \nabla\vec{v} + \frac{1}{R_m^2}\left( (\nabla\times\vec{B})\cdot(\nabla\times\vec{C}) + \nabla\cdot\vec{B}\nabla\cdot\vec{C} \right) \right) \d \vec{x},
\end{equation}
\begin{align}\label{a1} 
    a_1((\vec{u},\vec{B}), (\vec{v},\vec{C}), (\vec{w},\vec{D})) := \frac{1}{N}\int_\Omega &(\vec{u}\cdot\nabla)\vec{v} \cdot \vec{w} \d\vec{x} \notag \\
    & - \frac{1}{R_m}\int_\Omega \left( (\nabla\times\vec{C})\times\vec{B}\cdot\vec{w} - (\nabla\times\vec{D})\times\vec{B}\cdot\vec{v} \right) \d\vec{x},
\end{align}
and
\begin{equation}\label{b}
    b(\vec{v},q) := -\int_\Omega q\nabla \cdot \vec{v} \d\vec{x}.
\end{equation}
The weak formulation reads: find $(\vec{u},\vec{B},p)\in\vec{W}$, such that
\begin{equation}\label{wMHD}
    \begin{aligned}
        a_0((\vec{u},\vec{B}), (\vec{v},\vec{C})) + a_1((\vec{u},\vec{B}), (\vec{u},\vec{B}), (\vec{v},\vec{C})) + b(\vec{v},p) &= \int_\Omega \vec{f} \cdot \vec{v} \d\vec{x} \quad \forall (\vec{v},\vec{C})\in \vec{V}, \\
        b(\vec{u},q) &= 0 \quad \forall q\in L^2_0(\Omega);
    \end{aligned}
\end{equation}
see, \cite{Gunz1991} for details. Handling the term $a_1$ above is the most tedious part in proving certain properties of the total nonlinear form, such as continuity or boundedness. In particular, in order to prove boundedness of $a_1$, one has to show
\begin{align*}
    \sum_{i,j=1}^3 &\|u_j\partial^{e_j}v_iw_i\|_{L^1(\Omega)} + \sum_{\substack{i,j=1\\i\neq j}}^3 \|\partial^{e_j}C_iB_jw_i\|_{L^1(\Omega)} + \sum_{\substack{i,j=1\\i\neq j}}^3 \|\partial^{e_j}D_iB_jv_i\|_{L^1(\Omega)} \\
    & \quad + \sum_{\substack{i,j=1\\i\neq j}}^3 \|\partial^{e_i}C_jB_jw_i\|_{L^1(\Omega)} + \sum_{\substack{i,j=1\\i\neq j}}^3 \|\partial^{e_i}D_jB_jv_i\|_{L^1(\Omega)} \\
    & \lesssim \|\vec{u}\|_{H^1(\Omega)}\|\vec{v}\|_{H^1(\Omega)}\|\vec{w}\|_{H^1(\Omega)} + \|\vec{B}\|_{H^1(\Omega)}\|\vec{C}\|_{H^1(\Omega)}\|\vec{w}\|_{H^1(\Omega)} + \|\vec{B}\|_{H^1(\Omega)}\|\vec{D}\|_{H^1(\Omega)}\|\vec{v}\|_{H^1(\Omega)},
\end{align*}
for all $(\vec{u},\vec{B}),(\vec{v},\vec{C}),(\vec{w},\vec{D})\in\vec{V}$, where $e_1=(1,0,0)$, $e_2=(0,1,0)$ and $e_3 = (0,0,1)$. We prove the above estimate with the application of Algorithm \ref{alg:proof}, with number of MCTS iterations $n_\MCTS=1000$, for each term (out of 33 in total) on the above sums individually, followed by a trivial combination of the resulting inequalities; as in the previous example, the respective \texttt{python} codes and \texttt{.pdf} output with the complete proof, can be found in the \href{https://github.com/pparaschis/MCTS-proof-automation}{\texttt{github} repository}.

\subsection{Upper bounds from Gowers norms.}
We also consider two examples from the model problem \eqref{gowers}. For the sake of brevity, we omit the details and refer to the \href{https://github.com/pparaschis/MCTS-proof-automation}{\texttt{github} repository} for the \texttt{python} codes --- developed entirely by \texttt{codex}, contrary to the respective codes for proving Sobolev norm estimates --- and the \texttt{.pdf} outputs, presenting the automated proofs of the estimates
\begin{equation}\label{INEQ1}
    \left| \mathbb{E}_{x_1,x_2\in\mathbb{Z}_{101}^n}\left[ f_1(x_1)f_2(x_1 + x_2)f_3(x_1 + 2x_2) \right] \right| \leq \|f_1\|_{U^2(\mathbb{Z}_{101}^n)},
\end{equation}
and
\begin{align}\label{INEQ2}
    | \mathbb{E}_{x_1,x_2,x_3\in\mathbb{Z}_{101}^n}[&f_1(x_1)f_2(x_1 + x_3)f_3(x_1 + x_2)f_4(x_1 + x_2 + x_3) \notag \\
    &\times f_5(x_1 + 2x_2 + 3x_3)f_6(2x_1 + 3x_2 + 6x_3)] | \leq \|f_1\|_{U^2(\mathbb{Z}_{101}^n)}^{1/4}.
\end{align}
The standard three-term progression bound \eqref{INEQ1} is proved in \cite[Fact 1.1.2]{Manners2}. The six-form system in \eqref{INEQ2} appears in \cite[Example 1.1.6]{Manners2}, where a bound by a positive power of the $U^2$-norm is established, with a generic power $2^{-M}$, instead of the power $1/4$ presented herein.

\section{Concluding remarks}\label{sec:concl}
We presented a framework for automated proof construction in which mathematical estimates are encoded as states and valid inequalities as actions, while Monte Carlo tree search is used to select promising proof steps. The approach was developed in detail for Sobolev multiplication estimates and successfully applied to both a basic product inequality and a trilinear estimate arising in stationary magnetohydrodynamics; a second implementation for Gowers norm bounds showed that the same framework extends to a substantially different analytical setting. In all cases, the output consists of explicit chains of standard mathematical estimates, so the resulting proofs remain independently verifiable.

\section*{Declaration of AI use}
An OpenAI large language model was used for writing assistance, to modify the authors’ original code for \eqref{model}, and to define the state and action spaces and write the implementation for \eqref{gowers}. The authors reviewed these contributions and take responsibility for the correctness of the manuscript.

\section*{Acknowledgements}
The author MF received funding from the Deutsche Forschungsgemeinschaft (DFG, German
Research Foundation) – Project-ID 258734477 – SFB 1173, the Austrian Science Fund (FWF) under the special research program Taming complexity in PDE systems (grant SFB F65) as well as projects I6667-N and P36150. The authors MF and PP were also supported by
the European Research Council (ERC) grant OPTIMAL (grant agreement No. 101125225).

\end{document}